\documentclass[conference]{ieeeconf}

\IEEEoverridecommandlockouts

\usepackage{amsmath,amssymb}
\usepackage{booktabs}
\usepackage{multirow}
\usepackage{graphicx}
\usepackage{cite}
\usepackage{hyperref}

\usepackage{soul}
\usepackage{xcolor}
\sethlcolor{yellow}

\title{\LARGE \bf
Strike and Release: Proximity-Guided
Transient-Contact Control for Robotic Percussion
}

\author{
Hongyi Yang, Ran Duan, and Chenxi Xiao$^\dagger$
\thanks{$^\dagger$ denotes the corresponding author.}
\thanks{
Hongyi Yang and Chenxi Xiao are with the School of Information
Science and Technology, ShanghaiTech University, Shanghai, China.
{\tt\footnotesize \{yanghy22022, xiaochx\}@shanghaitech.edu.cn}
}
\thanks{
Ran Duan is with the Department of Land Surveying and Geo-Informatics,
The Hong Kong Polytechnic University, Hong Kong, China.
{\tt\footnotesize ran.rd.duan@polyu.edu.hk}
}
\thanks{
This work was supported by the Natural Science Foundation of Shanghai
(Grant No. 25ZR1402370), and partially supported by Key Laboratory of Intelligent Perception and Human-Machine Collaboration (ShanghaiTech University), Ministry of Education.
The experiments were supported by the Core Facility Platform of Computer
Science and Communication (SIST) and GenAI platform, ShanghaiTech University.
}%
\thanks{
Project page:
\href{https://eyhy.github.io/proximity-trigger/}
{https://eyhy.github.io/proximity-trigger/}
}
}

\begin{document}
\maketitle

\begin{abstract}
Robotic percussion requires precisely timed impacts followed by rapid
mallet retraction to produce clear, repeatable tones. Contact-feedback
strategies initiate retraction only after impact and are therefore affected by sensing and actuation delays, whereas fixed joint-position triggering is sensitive to calibration and tracking errors as well as variations in the relative geometry of the robot and instrument. To address these limitations, we propose a proximity-guided transient-contact framework that triggers retraction relative to the observed instrument surface. A wrist-mounted time-of-flight sensor monitors the final approach and generates a pre-contact
event that reverses the commanded distal-joint velocity. Residual momentum completes the strike, while joint-space impedance control accommodates impact and geometric uncertainty. Minimum-jerk interpolation generates smooth transitions from the terminal configuration of one strike to the ready
configuration of the next. We evaluated the framework on a Franka Research~3 robot performing five multi-note sequences comprising 1,580 commanded strikes. In the evaluated setup, the proposed method increased the aggregate strike success rate from 74.18\% to 97.34\% compared with a fixed joint-position-triggering baseline. Across 122 paired transitions, minimum-jerk interpolation reduced the median terminal joint-velocity root-mean-square (RMS) from 0.1553~rad/s to 0.0049~rad/s. These results demonstrate that pre-contact proximity triggering provides an effective execution primitive for repeated transient-contact percussion.
\end{abstract}

\section{Introduction}
Anticipation is a central feature of skilled sensorimotor behavior. Rather than waiting for physical contact to occur, humans and animals often begin preparing the appropriate post-contact response in advance. Such prospective control is particularly valuable in transient-contact tasks, where the interaction duration is short and purely reactive feedback may arrive too late to shape the outcome. Robotic percussion is a representative example: producing a
clear tone requires accurate impact timing and location, sufficient
pre-impact velocity, and rapid mallet release
~\cite{kim2014drum,long2015striking}. Excessive stiffness may increase
impact loads and inhibit rebound, while delayed retraction can prolong
mallet--surface contact and suppress the instrument's free vibration
~\cite{kim2014drum,wang2023impactqp}.

Existing robotic musical systems have addressed improvisation, rhythmic coordination, whole-body motion, and contact-rich stick manipulation using dedicated mechanisms and general robotic platforms
~\cite{weinberg2006haile,hoffman2010shimon,shahid2025robot,
fang2026dexdrummer}. However, the low-level timing required to terminate an individual impact (stick retraction) remains less explicitly studied. Retraction based on joint-torque, force, or tactile feedback can begin only after impact
has produced a detectable response~\cite{deluca2005sensorless,
haddadin2008collision}. Sensing, filtering, communication, and command
update delays may therefore prolong contact. A fixed joint-position
trigger avoids post-contact sensing, but its timing depends on robot
calibration, trajectory tracking, and the relative pose between the
mallet and instrument. A threshold that is too conservative may cause a missed or weak strike, whereas a deeper threshold may delay release and produce a damped tone.

\begin{figure}[!t]
    \centering
    \includegraphics[width=\columnwidth]{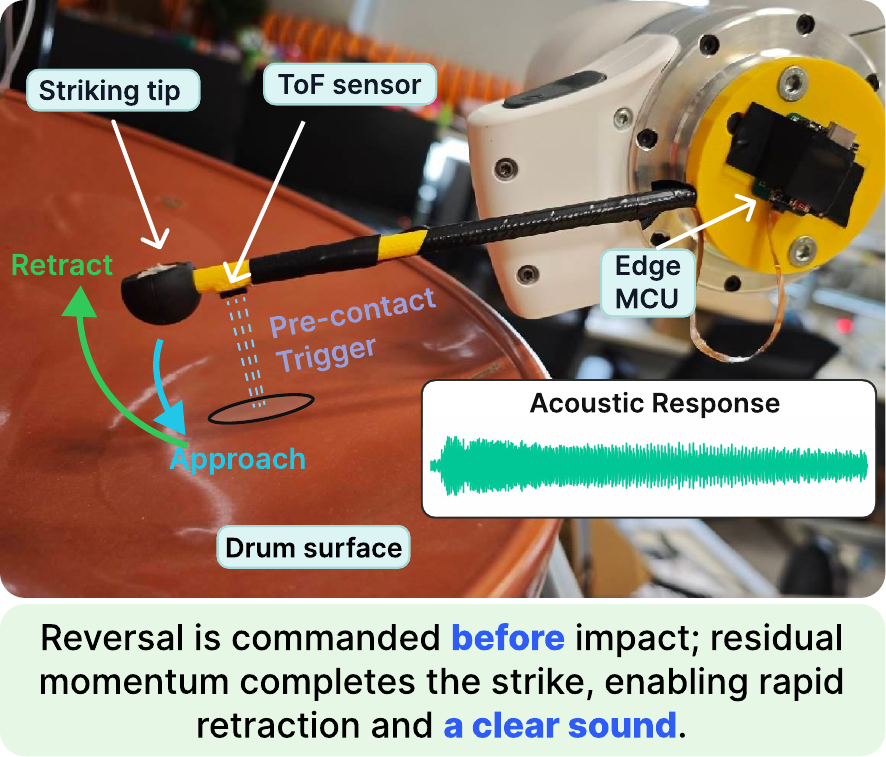}
    \caption{
    Proximity-triggered retraction during the final approach promotes rapid mallet release after impact.
    }
    \label{fig:teaser}
    \vspace{-2mm}
\end{figure}

To bridge the gap, we formulate mallet release as a predictive, surface-relative triggering
problem~\cite{yang2017pretouch}. As illustrated in
Fig.~\ref{fig:teaser}, a wrist-mounted time-of-flight sensor monitors the
instrument during the final approach. When the measured distance reaches
a note-specific threshold, a pre-contact event switches the commanded
distal-joint motion from approach to retraction. Although command reversal occurs before physical contact, residual incoming momentum completes the strike while promoting rapid post-impact separation. Joint-space impedance control accommodates impact and geometric uncertainty, and minimum-jerk interpolation generates smooth transitions between successive ready configurations.

The contributions of this work are as follows:
\begin{itemize}
\item We investigate repeated percussion on a general-purpose robotic platform and formulate retraction as a surface-relative, pre-contact triggering problem.

\item We develop a wrist-mounted proximity-sensing module that triggers retraction before contact. Across 1,580 commanded strikes, with 790 per condition, proximity triggering increases aggregate strike success from 74.18\% to 97.34\% relative to a fixed joint-position trigger in the evaluated setup.

\item We evaluate the proposed framework on a torque-controlled manipulator across 1,580 commanded strikes and analyze strike reliability. Across 122 paired transitions, minimum-jerk interpolation yields a median pairwise reduction of 96.41\% in joint-velocity RMS during the final 100 ms of each transition.
\end{itemize}

\section{Related Work}
\label{sec:related_work}

\subsection{Robotic Musical Performance}

Robotic musical performance investigates how robots perceive, generate, and physically execute musical structures. It provides a challenging testbed for rhythmic synchronization, repeated high-speed motion, and coordinated physical interaction with instruments. Early systems such as Haile \cite{weinberg2006haile} and Shimon \cite{hoffman2010shimon} focused on machine listening, improvisation, and human--robot collaboration using dedicated musical robots~\cite{cicconet2013ensemble,kim2014drum}. More recent studies have increasingly adopted
learning-based methods~\cite{zakka2023robopianist}. Karbasi et al.\ used intrinsically motivated reinforcement learning to
train underactuated robotic drummers, showing that the resulting rhythmic
patterns were shaped by both the learning process and the robots' physical
dynamics~\cite{karbasi2024embodied}. More recently, Robot Drummer represented percussion scores as timed contact sequences and learned long-horizon humanoid drumming policies through reinforcement learning~\cite{shahid2025robot}. DexDrummer further combined trajectory planning and residual reinforcement learning to address bimanual coordination, in-hand drumstick control, and contact-rich long-horizon performances~\cite{fang2026dexdrummer}.

These systems represent substantial progress in high-level rhythm execution, whole-body coordination, and dexterous musical manipulation. However, they generally treat each strike as part of a planned or learned action sequence rather than explicitly addressing the low-level timing needed to terminate contact immediately after impact. Our goal is not to surpass these methods in musical intelligence or dexterity, but to provide a lightweight execution primitive that translates high-level strike commands into reliable transient contact. A wrist-mounted proximity sensor anticipates contact and triggers retraction before impact, while compliant torque control accommodates residual impact and geometric uncertainty.

\subsection{Impact-Aware Manipulation}

Impact-aware manipulation studies robotic interactions in which rapid contact transitions produce impulsive forces, velocity discontinuities, and potentially unstable feedback responses. Its objective is to regulate robot motion before, during, and after impact while maintaining task performance and mechanical safety~\cite{salehian2016softcatch,wang2023impactqp}.
Khurana and Billard introduced the hitting flux metric and a constrained control framework that enables robots to execute repeatable strikes with desired contact direction, speed, and inertia~\cite{khurana2024impact}. Reference-spreading control connected pre-impact and post-impact vector fields through an impact model, reducing feedback peaks during contact transitions~\cite{vansteen2022simultaneous}. More recently, IMA-Catcher combined pre-impact motion optimization with learned post-impact energy dissipation for nonprehensile catching of moving objects~\cite{tassi2025imacatcher}. These approaches provide more general and theoretically sophisticated impact-handling mechanisms than the method proposed in this paper.

Nevertheless, most existing methods target momentum regulation, object catching, or stable post-impact interaction, and often require impact models, object-state estimation, or online trajectory optimization. Such formulations are not directly designed for repeated percussion, where the key objective is not to establish or stabilize contact, but to prevent the mallet from remaining on the instrument surface after a short impact. Purely reactive impedance or torque feedback also cannot eliminate the causal delay of detecting contact after it has occurred. Our method bridges this gap by using a pre-contact distance event to initiate retraction before sustained loading develops. The resulting framework is less general than model-based impact optimization, but is computationally lightweight, interpretable, and directly applicable to repeated transient-contact tasks executed by a general-purpose torque-controlled manipulator.

\begin{figure*}[!t]
    \centering
    \includegraphics[width=\textwidth]{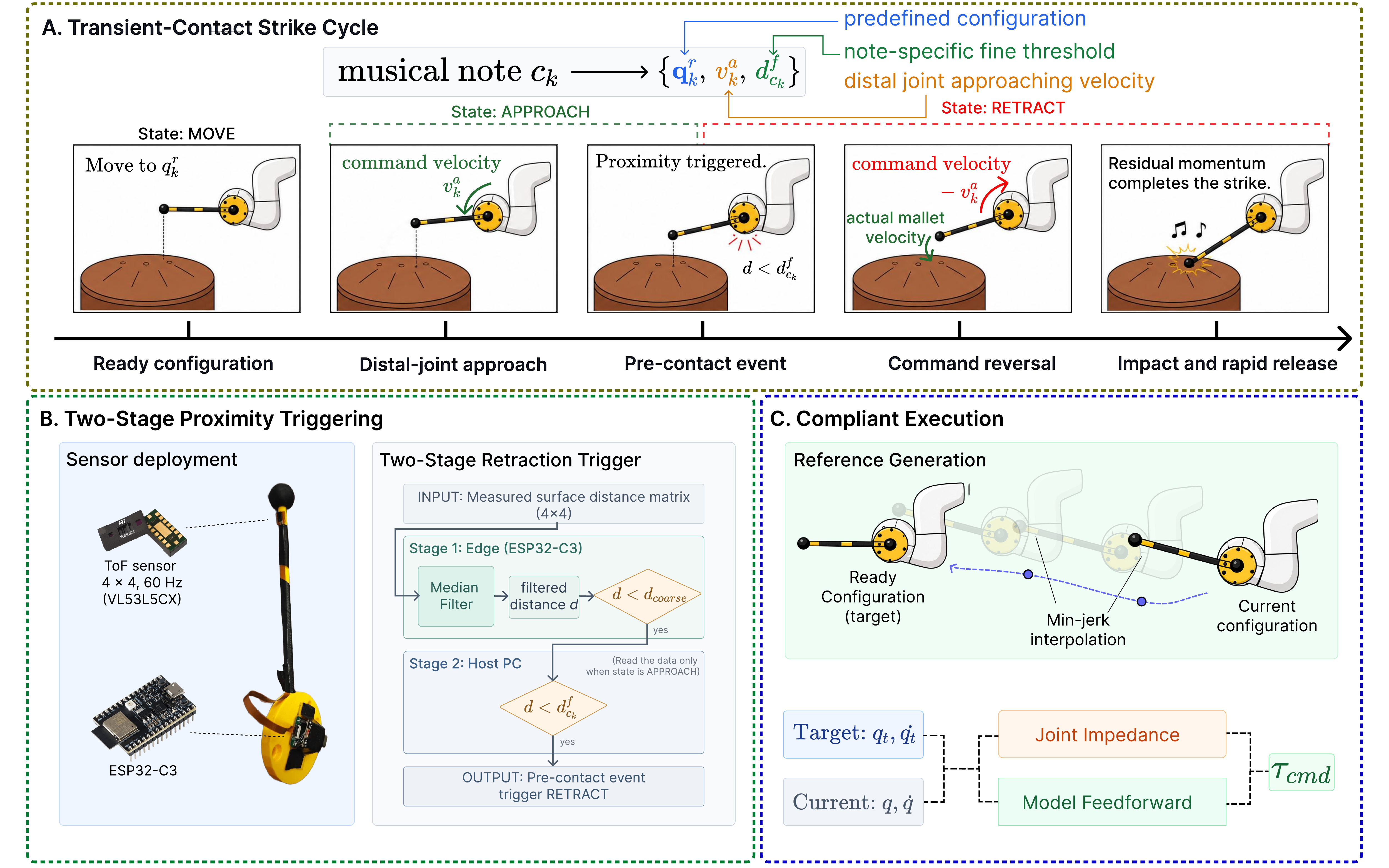}
    \caption{
        Overview of the MOVE–APPROACH–RETRACT cycle, two-stage proximity trigger, and compliant 1-kHz execution.
    }
    \label{fig:architecture}
    \vspace{-2mm}
\end{figure*}

\section{Method}
\label{sec:method}

\subsection{Problem Formulation and System Overview}
\label{subsec:overview}

We consider a percussion sequence containing $N$ commanded strikes,
\begin{equation}
    \mathcal{S}
    =
    \left\{
    \mathbf{q}^{r}_k,\,
    v^{a}_k,\,
    d^{f}_{c_k}
    \right\}_{k=1}^{N},
\end{equation}
where $\mathbf{q}^{r}_k\in\mathbb{R}^{7}$ is the ready configuration
associated with the target note, $v^{a}_k$ is the approach velocity
assigned to the distal joint, and $c_k\in\{1,\ldots,8\}$ denotes the
target-note index. The corresponding host-side note-specific fine threshold is denoted
by $d^{f}_{c_k}$. The
remaining joints are regulated around $\mathbf{q}^{r}_k$ during striking.
To produce a clear sound, the
objective is to produce a short impact and initiate retraction before the
mallet remains pressed against the instrument surface.

As illustrated in Fig.~\ref{fig:architecture}, the proposed framework comprises
(A) strike planning, (B) low-rate proximity sensing, and (C) high-rate
robot control. The target sequence is first converted into ready configurations,
distal-joint approach velocities, and proximity thresholds. During execution,
the host computer processes proximity events and updates a finite-state motion
command, while the robot controller tracks the latest reference through a
1-kHz torque-control loop.

\subsection{Strike Planning}
First, we maintain a state machine to plan and control the overall striking process. Specifically, each strike is organized into three controller states: \textsc{Move},
\textsc{Approach}, and \textsc{Retract}, and five conceptual moments,
as illustrated in Fig.~\ref{fig:architecture}. First, during
\textsc{Move}, the robot transitions from the previous configuration to
$\mathbf{q}^{r}_k$, while proximity triggering remains inactive.
Second, the controller enters \textsc{Approach}, and the distal joint
drives the mallet toward the instrument while the proximity sensor
monitors the surface. Third, a valid pre-contact event switches the
controller from \textsc{Approach} to \textsc{Retract}. The commanded
distal-joint velocity is then reversed, although the actual mallet
velocity may remain directed toward the surface briefly because of
inertia and controller compliance. This residual incoming momentum
completes the impact, while the early command reversal promotes rapid
separation immediately afterward. The controller remains in \textsc{Retract} until joint~7 reaches the
predefined withdrawal angle, after which it enters \textsc{Move} for
the next target.

\subsection{Two-Stage Proximity Triggering}
\label{subsec:sensing}

The key challenge in executing such strikes is initiating retraction early enough to terminate contact immediately after impact. This requires anticipating impact using the following distance-sensing mechanism. A VL53L5CX time-of-flight sensor is mounted near the robot wrist and oriented toward the instrument surface, providing a $4\times4$ array of distance measurements at 60~Hz~\cite{st2024vl53l5cx}. Unlike fixed joint-position triggering, target-relative proximity triggering directly accounts for variations in the mallet--surface geometry. Because the sensor's peripheral zones may capture the mallet, instrument boundary, or background, we retain only the distance measurements from the central region, and an ESP32-C3 computes the median of the distance measurements to suppress isolated sensing errors.

Retraction is triggered based on the measured distance. Specifically, after the
ESP32-C3 continuously filters the distance array and computes the median
valid-zone distance~$d$, if $d < d_{\mathrm{coarse}}$, the device transmits
the filtered distance as a compact two-byte integer. Keeping the coarse gating and median filtering on the embedded
device, rather than streaming full $4\times4$ frames to the host at
60\,Hz, shortens the event path and makes its latency predictable,
consistent with the near-sensor computing rationale of~\cite{zhu2026nearsensor}. 
Upon receiving the packet, the host computer applies the note-specific fine threshold
$d^{f}_{c_k}$ associated with the current target. A pre-contact event is
accepted only if $d < d^{f}_{c_k}$ and the robot is in the
\textsc{Approach} state. A valid event immediately transitions the robot to
the \textsc{Retract} state, updates the motion command, and returns a one-byte
acknowledgment to the embedded device. Subsequent events are ignored until the
next strike, preventing repeated state transitions within the same contact
cycle.

\subsection{Strike Motion and Compliant Execution}
\label{subsec:motion_control}

To enable the robot end effector to move smoothly from the terminal configuration of the previous strike to the ready
configuration of the next, we follow the minimum-jerk formulation of Flash and Hogan~\cite{flash1985coordination} and apply the corresponding rest-to-rest quintic time scaling independently to each joint:
\begin{equation}
\begin{aligned}
q_j(t)={}&q_{j,0}+
(q_{j,f}-q_{j,0})
\left(10s^3-15s^4+6s^5\right),\\
& s=\frac{t}{T},\qquad t\in[0,T],
\end{aligned}
\label{eq:minjerk}
\end{equation}
where ($q_{j,0}$) and ($q_{j,f}$) are the initial and target positions of the $j$-th joint, respectively, and $T$ is the prescribed transition duration (here, $T = 2\,\mathrm{s}$). The resulting trajectory has zero velocity and acceleration at the endpoint, so that each approach
begins from a smooth and repeatable state.

Because the contact time and local surface geometry cannot be known exactly, rigid position tracking may generate large impact torques. We therefore execute the motion using a 1-kHz joint-space impedance controller with model-based feedforward compensation~\cite{hogan1985impedance}:
\begin{equation}
    \boldsymbol{\tau}
    =
    \boldsymbol{\tau}_{\mathrm{ff}}
    +
    \mathbf{K}_{p}\!\left(\boldsymbol{q}_{d}-\boldsymbol{q}\right)
    +
    \mathbf{K}_{d}\!\left(\dot{\boldsymbol{q}}_{d}-\dot{\boldsymbol{q}}\right),
    \label{eq:impedance}
\end{equation}
where \(\boldsymbol{\tau}_{\mathrm{ff}}\) compensates for the modeled robot dynamics, and \(\mathbf{K}_{p}\) and \(\mathbf{K}_{d}\) are diagonal stiffness and damping matrices. The desired joint position and velocity are updated at each control cycle, enabling compliant accommodation of impact-induced deviations while preserving repeatable strike execution.

\section{Experiments}
\label{sec:experiments}

\subsection{Experimental Setup and Protocol}
\label{subsec:experimental_setup}

\begin{figure}[t]
    \centering

    \begin{minipage}[b]{0.485\columnwidth}
        \centering
        \begin{minipage}[c][0.75\linewidth][c]{\linewidth}
            \centering
            \includegraphics[
                width=\linewidth,
                trim=8 8 8 8,
                clip
            ]{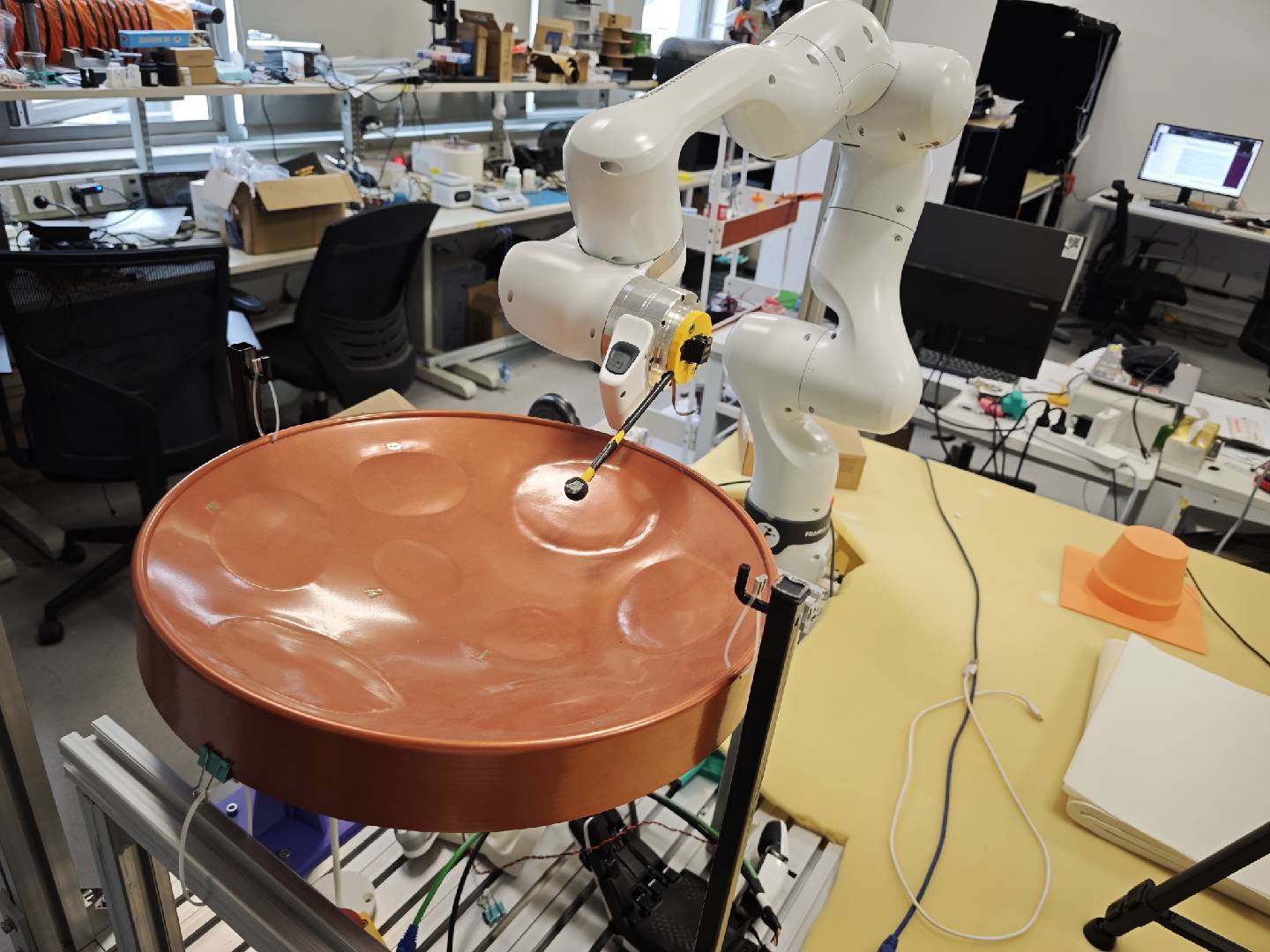}
        \end{minipage}
        \par\vspace{0.2em}
        {\footnotesize (a)}
    \end{minipage}
    \hfill
    \begin{minipage}[b]{0.485\columnwidth}
        \centering
        \begin{minipage}[c][0.75\linewidth][c]{\linewidth}
            \centering
            \includegraphics[
                angle=90,
                origin=c,
                width=\linewidth
            ]{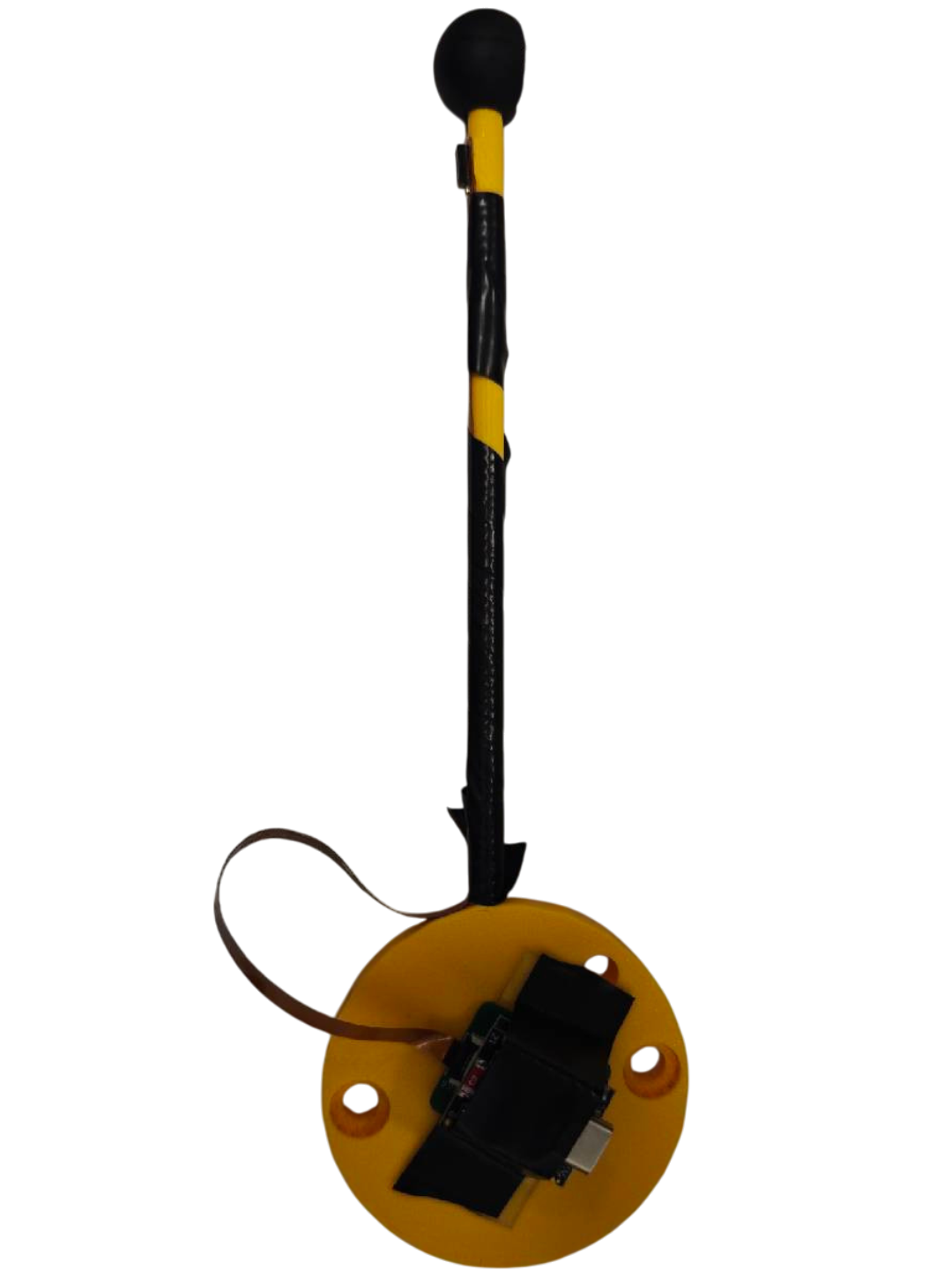}
        \end{minipage}
        \par\vspace{0.2em}
        {\footnotesize (b)}
    \end{minipage}

    \caption{
        Experimental setup: (a) FR3 and steel tongue drum; (b) wrist-mounted ToF sensor and mallet.
    }
    \label{fig:experimental_setup}
    \vspace{-0.8em}
\end{figure}

\textbf{Hardware setup. }Experiments were conducted on a Franka Research~3 robot equipped
with a custom rubber-tip mallet and a wrist-mounted VL53L5CX
multi-zone ToF sensor, as shown in Fig.~\ref{fig:experimental_setup}.
The robot struck a 40-cm steel tongue drum under joint-space torque
control executed at 1~kHz through the Franka Control Interface (FCI) and Polymetis~\cite{polymetis2021}. The sensor operated in a $4\times4$ mode at 60~Hz with a 5-ms
integration time. The edge-side coarse threshold was fixed at
$d_{\mathrm{coarse}}=70$~mm, while the host-side fine threshold
$d^{f}_{c_k}$ was calibrated separately for each target note, as listed in Table~\ref{tab:trigger_parameters}.

\textbf{Experimental Parameters. }Five songs were repeated five times under each trigger condition, yielding 790 strikes per condition (1,580 in total). For each of eight notes, the joint-position and distance thresholds were separately tuned in preliminary trials by an experimenter, aiming to obtain reliable contact without premature retraction or prolonged loading. Calibration trials were not included in the 1,580 strikes, and all thresholds were fixed before evaluation. Both methods therefore used a single, separately calibrated, note-specific switching threshold, although the corresponding switching variables differed. The note-specific ready configurations were manually calibrated before
evaluation to align the mallet with the corresponding target
regions.
The note-specific triggering parameters are summarized in
Table~\ref{tab:trigger_parameters}, and impedance gains ($Kp = [600, 600, 600, 600, 250, 150, 20],
        Kd = [40, 40, 40, 40, 25, 15, 5]$) and approach/retraction velocities ($|v| = 1\,\mathrm{rad/s}$) were identical across conditions.

\begin{table}[t]
    \caption{
    Note-specific position and distance thresholds.
    }
    \label{tab:trigger_parameters}
    \centering
    \footnotesize
    \setlength{\tabcolsep}{5pt}
    \renewcommand{\arraystretch}{1.05}
    \begin{tabular}{@{}lcc@{}}
        \toprule
        Target
        & Position threshold
        & Fine threshold \\
        & (rad)
        & (mm) \\
        \midrule
        C1 & -0.5715 & 15  \\
        C2 & -0.5413 & 35 \\
        C3 & -0.6408 & 17 \\
        C4 & -0.6080 & 30 \\
        C5 & -0.6214 & 30 \\
        C6 & -0.6144 & 23 \\
        C7 & -0.6406 & 20 \\
        D1 & -0.6467 & 22 \\
        \bottomrule
    \end{tabular}
\end{table}

\textbf{Metrics.}
A strike was considered successful only when the mallet contacted the intended
region and produced a clear, non-muffled sound. Outcomes were manually labeled by one author from synchronized video and audio recordings, with knowledge of the triggering condition. We report the end-to-end strike
success rate (SR):
\begin{equation}
    \mathrm{SR}=
    \frac{N_{\mathrm{success}}}{N_{\mathrm{total}}}\times100\%,
    \label{eq:success_metrics}
\end{equation}
where $N_{\mathrm{success}}$ and $N_{\mathrm{total}}$ denote the numbers of
successful and commanded strikes, respectively. This end-to-end binary metric captures both successful target contact and perceptually acceptable sound production. The sound-quality assessment was subjective, and no separate objective acoustic metric was used.

\subsection{Qualitative Analysis of Release Timing and Sound Quality}

\begin{figure*}[!t]
    \centering

    \includegraphics[
        width=0.96\textwidth
    ]{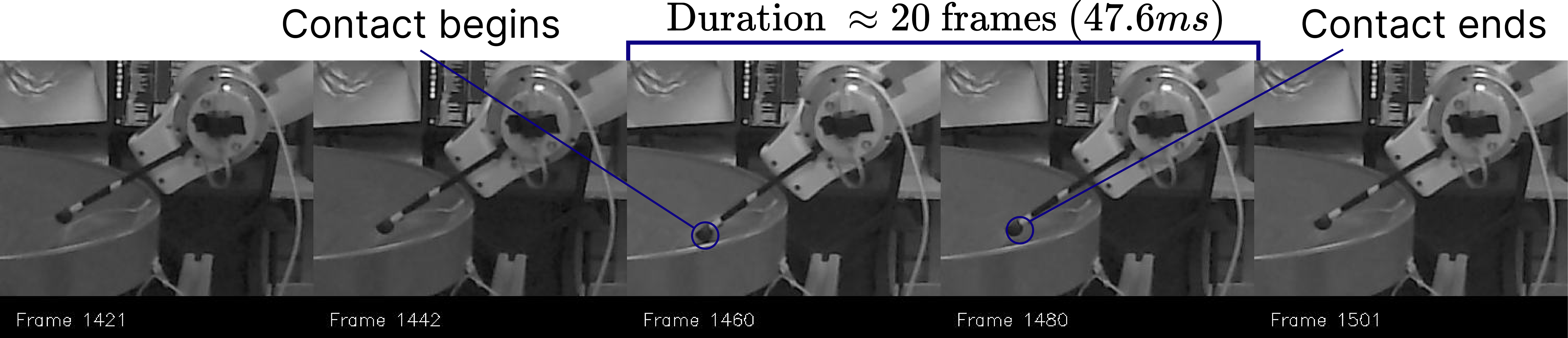}
    \par\vspace{-1.2mm}
    {\footnotesize (a)}
    \par\vspace{0.5mm}

    \includegraphics[
        width=0.96\textwidth
    ]{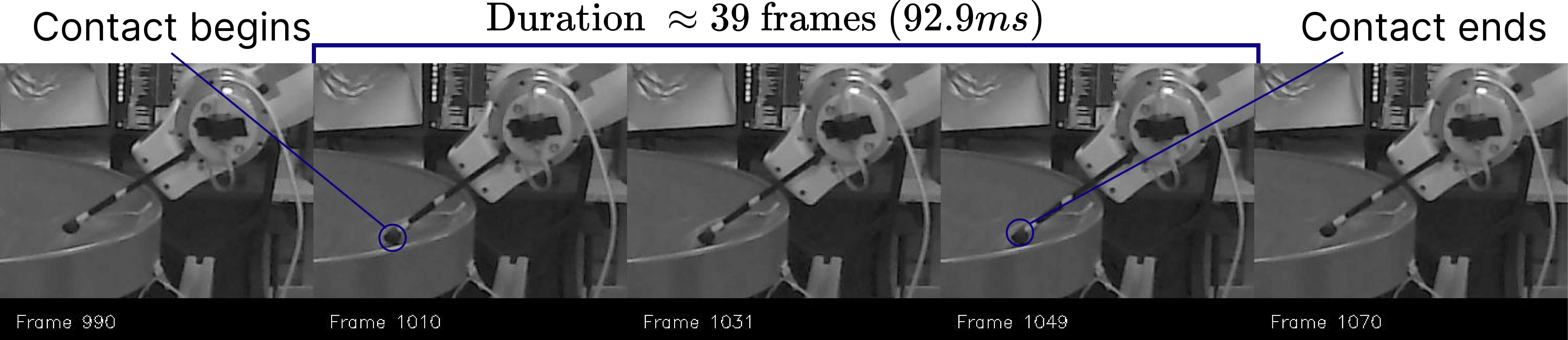}
    \par\vspace{-1.2mm}
    {\footnotesize (b)}
    \par\vspace{0.5mm}

    \begin{minipage}[t]{0.455\textwidth}
        \centering
        \includegraphics[
            width=\linewidth
        ]{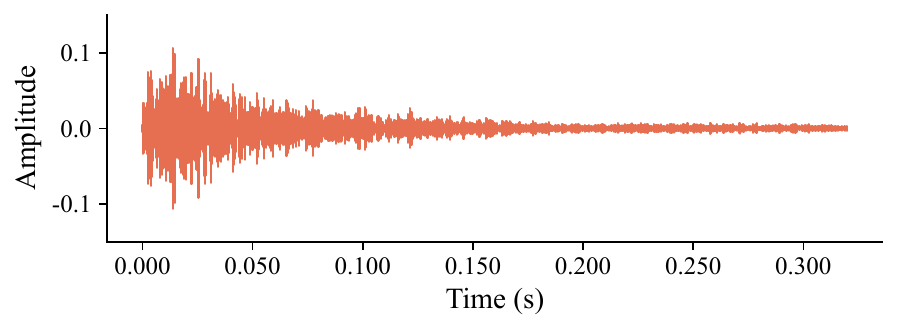}
        \par\vspace{-1.2mm}
        {\footnotesize (c)}
    \end{minipage}
    \hspace{0.01\textwidth}
    \begin{minipage}[t]{0.455\textwidth}
        \centering
        \includegraphics[
            width=\linewidth
        ]{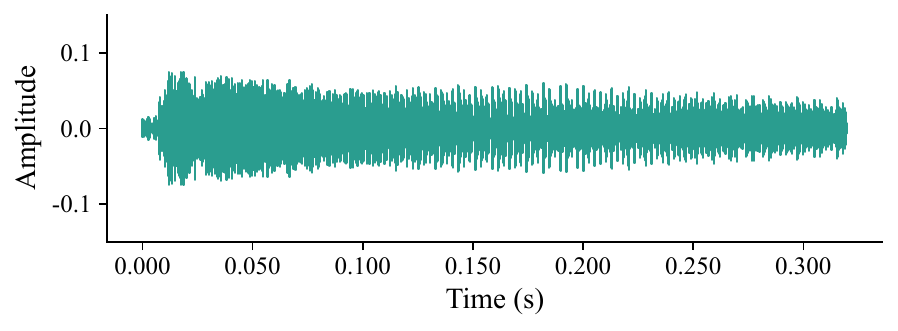}
        \par\vspace{-1.2mm}
        {\footnotesize (d)}
    \end{minipage}

    \vspace{-0.5mm}

    \caption{
        Representative short- and long-contact examples obtained by varying the reversal threshold within the position-triggered controller.
        (a) Earlier reversal with a short contact interval of approximately
        20 video frames ($47.6\,\mathrm{ms}$).
        (b) Later reversal with a longer contact interval of approximately
        39 video frames ($92.9\,\mathrm{ms}$).
        (c) Acoustic waveform corresponding to the long-contact example in (b).
        (d) Acoustic waveform corresponding to the short-contact example in (a).
    }
    \label{fig:timing_effect}
    \vspace{-2mm}
\end{figure*}

First, we qualitatively examined how mallet release timing affects the resulting
sound. To this end, we conducted a controlled study comparing sounds produced
with different contact durations under a position-triggered controller. For
the same target note, the robot configuration, impedance gains, and approach
and retraction velocities were held fixed, while the joint-position threshold
for command reversal was varied. One threshold triggered retraction earlier in
the approach trajectory, whereas the other delayed reversal, resulting in a
longer mallet--surface contact duration. Representative 420-fps high-speed
recordings and synchronized acoustic responses are shown in
Fig.~\ref{fig:timing_effect}.

The acoustic responses exhibit a clear qualitative difference: the
shorter-contact example produces a more sustained oscillation, whereas the
longer-contact example decays more rapidly. High-speed camera observations
help explain this difference. Earlier command reversal promotes outward mallet
motion shortly after impact, enabling rapid separation from the drum surface.
In contrast, later reversal allows the mallet to remain in contact with the
surface for longer, thereby suppressing vibration. These representative observations qualitatively illustrate how command-reversal timing affects mallet release and the resulting acoustic response, highlighting the importance of rapid, early retraction.

\subsection{Position Trigger Versus Proximity Trigger}
\label{subsec:trigger_comparison}

Although retraction can be initiated using a user-specified joint-position
threshold, uncertainty in the relative mallet--surface geometry can lead to
variations in contact duration and sound quality. To evaluate whether
target-relative distance measurements improve strike reliability, we compare
the proposed proximity trigger with a position-triggered baseline. Each
triggering method was evaluated over 790 commanded strikes. The position
trigger resulted in 586 successful strikes (74.18\% SR), whereas the proximity
trigger resulted in 769 successful strikes (97.34\% SR).
Table~\ref{tab:success} summarizes the results for all five songs. The proposed
proximity trigger improved the strike success rate for every song, with
absolute gains ranging from 18.57 to 29.29 percentage points.

\begin{table}[t]
    \caption{
        Strike success rates under position- and
        proximity-triggered retraction.
    }
    \label{tab:success}
    \centering
    \footnotesize
    \renewcommand{\arraystretch}{1.12}

    \begin{tabular*}{\columnwidth}{
        @{\extracolsep{\fill}}
        l
        r
        r
        r
        @{}
    }
        \toprule
        Target sequence
        & \shortstack{Position\\SR (\%)}
        & \shortstack{Proximity\\SR (\%)}
        & \shortstack{$\Delta$SR\\(p.p.)} \\
        \midrule
        Twinkle Twinkle
        & 78.10
        & 96.67
        & 18.57 \\

        School Song
        & 72.00
        & 96.80
        & 24.80 \\

        Looking for Friends
        & 68.57
        & 97.86
        & 29.29 \\

        Kindergarten
        & 75.65
        & 97.39
        & 21.74 \\

        Drop a Handkerchief
        & 74.50
        & 98.00
        & 23.50 \\

        \midrule
        \textbf{Aggregate}
        & \textbf{74.18}
        & \textbf{97.34}
        & \textbf{23.16} \\
        \bottomrule
    \end{tabular*}

    \vspace{-0.5em}
\end{table}

Aggregated over all strikes, proximity triggering increased SR from
74.18\% to 97.34\%, an absolute improvement of 23.16 percentage points. Across the 25 runs per condition (five repetitions of each of five songs), the mean $\pm$ standard deviation of per-run SR was $73.76\pm7.65\%$ for position triggering and $97.34\pm2.85\%$ for proximity triggering.
The lower variation is consistent with the hypothesis that direct
surface-distance observation reduces sensitivity to geometric and
tracking variations compared with a fixed joint-position threshold.

\subsection{Minimum-Jerk Transition Ablation}
\label{subsec:minjerk_ablation}

We evaluated the effect of minimum-jerk interpolation using 122 pairs of \textsc{Move} transitions collected from five musical sequences. Within each pair, the transitions had matched initial and final joint configurations and identical durations, enabling a direct comparison between linear and minimum-jerk interpolation. Before the comparison, the measured joint velocities were processed using a fourth-order, zero-phase Butterworth low-pass filter with a 20 Hz cutoff to suppress high-frequency measurement noise. Residual motion was then calculated as the RMS velocity across all seven joints during the final 100 ms of each \textsc{Move} transition, representing the motion remaining immediately before the next strike. Minimum-jerk interpolation reduced the median residual motion from 0.1553 rad/s to 0.0049 rad/s, with a median pairwise reduction of 96.41\%. Consistent reductions were observed across all five musical sequences. Therefore, we conclude that minimum-jerk interpolation substantially reduced terminal joint motion and provided a more stationary initial condition for the subsequent strike.

\section{Conclusion, Discussion, and Future Work}
\label{sec:conclusion}

This paper presented a proximity-guided transient-contact framework for
repeated robotic percussion. The proposed system combines pre-contact surface sensing,
 compliant control, and trajectory planning to
produce short impacts followed by rapid mallet separation. Experiments
on five multi-note sequences showed that proximity-triggered retraction
increased the aggregate strike success rate from 74.18\% to 97.34\%
compared with fixed joint-position triggering. Minimum-jerk transitions
further reduced residual motion before successive strikes.

\textbf{Limitations and Future Work.} 
The evaluation was limited to one robot–instrument–mallet configuration and did not include a contact-feedback baseline or controlled surface-pose perturbations. The relative contributions of sensing delay and geometric uncertainty to the observed improvement therefore remain unverified. Moreover, the current system remains sensitive to missing or noisy distance measurements from the ToF sensor and relies on empirically tuned, note-specific thresholds. In addition, the fixed 2-s duration of the minimum-jerk transitions restricts the system to relatively slow, uniform note intervals, preventing accurate reproduction of faster or nonuniform rhythms. Future work will focus on learning adaptive triggering parameters from multimodal visual, acoustic, and tactile data and developing rhythm-aware trajectory scheduling. We also plan to extend the framework to reproduce human drumming demonstrations by jointly modeling these multimodal cues.

\bibliographystyle{IEEEtran}
\bibliography{references}

\end{document}